\documentclass{article}
\usepackage{graphicx} 
\usepackage{url}
\usepackage{hyperref}
\usepackage{amsfonts}
\usepackage{amsmath}
\usepackage{algorithm}
\usepackage{algpseudocode}
\usepackage{textcomp}
\usepackage[
backend=biber,
style=alphabetic,
sorting=ynt
]{biblatex}
\usepackage[table]{xcolor}
\usepackage{titlesec}

\titleformat{\paragraph}
{\normalfont\normalsize\bfseries}{\theparagraph}{1em}{}
\titlespacing*{\paragraph}
              {0pt}{3.25ex plus 1ex minus .2ex}{1.5ex plus .2ex}
              
\title{A comparison of two correlation losses and different strategies for Shallow and Deep Neural Networks}
\author{
    Filippo Portera\thanks{DAIS, Università degli studi "Ca' Foscari" di Venezia, Italy, Email: filippo.portera@unive.it} 
}

\date{January, 2027}

\begin{document}

\maketitle
\begin{abstract}
  We propose two convex losses for Neural Network algorithms. This work describe a step forward w.r.t. the previous article
  since we introduce a normalization scheme for the correlation matrix $S$ and a comparison of a class conditional error
  construction strategy. In addition, we carry on experiment with a triangular form of the correlation matrix $S$.
  The evaluation has been carried on 8 small UCI binary classification data-sets, and a preliminary experiment with the MNIST data-set.
  Coherently, results show that generalisation measures are not worse than the standard losses and, often, they are better in term of the accuracy measure.
  In our opinion, it should be considered a careful study of these losses, coupled with Support Vectror Machines and
  Support Vector Regression, even though the theory for those algorithms has not yet been developed.
\end{abstract}

\section{Introduction}
The effort here exposed consists in measuring the generalisation performances of Shallow and Deep Neural Networks for binary classificatin tasks with two novel loss functions.
We work with two generalised losses described initially in \cite{convex_portera}.
In order to generate the pattern correlation matrix $S$ we adopt a RBF kernel.
The significance of this work consists on the results obtained with these losses and several settings and data-sets.

Code is available at \href{https://github.com/fportera/SqrtLoss}{SqrtLoss on GitHub}.

\section{Related work}
This proposal is mainly based on the previous study \cite{convex_portera} and, as far as we know, there aren't other works that consider a pattern correlation matrix in order to weight classification errors.
We evaluate those losses with Neural Networks on some small UCI data-sets for binary classification tasks.

In the next section we present how to plug the generalised loss inside Neural Networks.

\section{Mathematical definition of the two losses studied}
We are evaluating binary classification algorithms.
So firstly, let $\beta_i$ the Binary Cross Entropy error on pattern $i$.
In addition, the samples $\vec{x_i} \in \mathbb{R}^d, i \in [1,..,N]$ are given, where $N$ is the number of training samples, $d$ is the number of input features, the related target values $y_i \in \{-1,1\}$, and, for example some \href{https://en.wikipedia.org/wiki/Radial\_basis\_function}{RBF functions}, the $N \times N$ matrix defined below:

\begin{equation}
  S_{i,j} =  e^{-\gamma_S ||\vec{x}_i - \vec{x}_j||^2} = e^{-\gamma_F (\vec{x}_i' \vec{x}_i -2 \vec{x}_i' \vec{x}_j + \vec{x}_j'\vec{x}_j)}
  \label{eq:S_matrix}
\end{equation}

where $\gamma_S$ is another hyper-parameter.

The baseline loss is then:

\begin{equation}
  \text{loss}_{\text{BCE}} = \frac{\sum_{i=1}^N \beta_i}{N}
\end{equation}

The two proposed losses are the full $S$ loss and the class conditional $SC$ loss:

\begin{equation}
  \text{loss}_S = \frac{\sqrt{\vec{\beta}}' S \sqrt{\vec{\beta}}} {N}
\end{equation}

\begin{equation}
  \text{loss}_{SC} = \frac{\sum_{i=1|y_i=1}^N\sum_{j=1|y_j=1}^N \sqrt{\beta_i} \sqrt{\beta_j} S_{i,j} + \sum_{i=1|y_i=-1}^N\sum_{j=1|y_j=-1}^N \sqrt{\beta_i} \sqrt{\beta_j} S_{i,j}} {N}
\end{equation}

The second loss is motivated by the hypothesis that focusing on separate output spaces could improve the generalization performances.

\subsection{Shallow Neural Networks and Deep Neural Networks}

We tested the proposed two losses with several small UCI binary classification data-sets.
For each data-set we asked to Gemini to produce the best relative Neural Netowork end we employed it for our experiments and all features have been standardized.
For shallow neural networks we pre-compute the $S$ matrix, and then use it on the whole training set.
In general, for UCI data-sets, they are shallow (max $4$ layers) Neural Networks with DropOut and Batch Normalisation layers.
While for Deep Neural Networks such as the one tested for the MNIST experiment, we compute the correlation matrix for the two losses
for each batch.
We adopted PyTorch as a framework for implementing and optimise those nets.

\section{Data-sets}
The binary classification data-set used are taken from \href{https://archive.ics.uci.edu/datasets}{UCI Data-sets} and from the MIST repository.
All data-sets are described in tables \ref{tab:UCI_datasets} and \ref{tab:MNIST_dataset}.

\begin{table}
  \begin{center}
    \rowcolors{2}{gray!25}{white}
    \begin{tabular}{ |c|c|c| }
      \rowcolor{gray!50}
      \hline
      Data-set  & Examples & Features \\ 
      \hline
      Sonar     & 205      & 60  \\
      Haberman  & 285      & 3   \\
      Heart     & 304      & 13  \\
      Iono      & 350      & 32  \\
      WDBC      & 569      & 30  \\
      Breast    & 699      & 9   \\
      German    & 1000     & 24  \\
      Rice      & 3810     & 7   \\
      Spambase  & 4601     & 57  \\      
      \hline
    \end{tabular}
    \caption{\label{tab:UCI_datasets} UCI Binary Classification data-sets dimensions}
  \end{center}
\end{table}

\begin{table}
  \begin{center}
    \rowcolors{2}{gray!25}{white}
    \begin{tabular}{ |c|c|c| }
      \rowcolor{gray!50}
      \hline
      Data-set  & Examples & Features       \\ 
      \hline
      MNIST     & 60000     & $28\times28$  \\      
      \hline
    \end{tabular}
    \caption{\label{tab:MNIST_dataset} UCI Binary Classification data-sets dimensions}
  \end{center}
\end{table}

\section{Matrix normalization scheme}

Each $S$ matrix can be normalised in order to determine its Symmetric Graph Laplacian:

\begin{equation}
  S_{n} = D^{-\frac{1}{2}} S D^{-\frac{1}{2}} 
\end{equation}

where:

\begin{equation}
  D = \text{diag}(d_1, d_2, \dots,  d_N),\ d_i = \sum_{j=1}^N S_{i,j}
\end{equation}

\section{S triangular matrix}

We hypothesize that the $S$ matrix could be too dense in order to weight patterns properly and we consider also it lower triangular part:

\begin{equation}
  \text{T}_{i,j} =
    \begin{cases}
      S_{i,j} & \text{if } i \ge j\\
      0 & \text{otherwise}
    \end{cases}       
\end{equation}

So the modified losses become:

\begin{equation}
  \text{loss}_{\text{T}} = \frac{\sqrt{\vec{\beta}}' T \sqrt{\vec{\beta}}} {N}
\end{equation}

\begin{equation}
  \text{loss}_{\text{TC}} = \frac{\sum_{i=1|y_i=1}^N\sum_{j=1|y_j=1}^N \sqrt{\beta_i} \sqrt{\beta_j} T_{i,j} + \sum_{i=1|y_i=-1}^N\sum_{j=1|y_j=-1}^N \sqrt{\beta_i} \sqrt{\beta_j} T_{i,j}} {N}
\end{equation}

\section{Cross validation}

In order to measure the performance of our alogorithms, we carry on a Nested Cross-Validation (NCV,  \cite{stone74}) procedure involving 5 outer loops and 3 inner loops for models selection.
The parameter is made of a list of 9 distinct $\gamma_S$ values. 

\section{Results}
In this section we present some novel results obtained with our losses compared with the BCE baseline.

\subsection{Complexity analysis}

We discuss some time and space complexity measures about the proposed algorithms.

On the Neural Network experiments, the time complexity is mainly driven by the number of epochs $e$, the number of examples $N$, the number of features $d$ of each example, the number of network weights $w$,
the batch-size $b$, and the type of loss adopted.

The algorithm that uses a standard loss has $4$ distinct functions that are called for each epoch and batch:

\begin{enumerate}
\item Batch model computation: $O(w\ b)$ 
\item Criterion computation: $O(b)$ 
\item Back-propagation: $O(w\ b)$ 
\item Optimisation(weights update): $O(w\ b)$ .
\end{enumerate}

Therefore, the complexity of the standard loss Neural Network algorithms is $O(e \frac{N}{b}\ w\ b) = O(e\ N\ w)$.

The algorithm that uses $L(\gamma_S)$ loss has still $4$ distinct functions that are called for each epoch and batch:

\begin{enumerate}
  \item Batch model computation: $O(w\ b)$ 
  \item Criterion computation: $\mathbf{O(b^2\ d)}$
  \item Back-propagation: $O(w\ b)$ 
  \item Optimisation(weights update): $O(w\ b)$ .
\end{enumerate}

So, comparing each of the $4$ functions described above, the second function is smaller than the other $3$ functions.

Since the search of the best $\gamma_S$ value takes 9 steps, the whole model selection algorithm has a time complexity of
$O(9 e \frac{N}{b}\ w\ b) = O(9\ e\ N\ w) $.

About space complexity, the whole $S$ matrix has to be computed once for small data-sets and shallow networks ($N \times N$ float numbers).
This is feasible as long as a $S = (N \times N)$ tensor fits into memory, in combination with the network weights.
Nevertheless, for bigger problems, we resorted to use $S = (b \times b)$ tensors allocated once per loss computation.

\subsection{Algorithms}

The results of the application of our two losses with several matrices to several data-sets can be found in the following sections.
SN is the algorithm that uses the $S_{n}$ matrix to weight errors and loss $\text{loss}_{\text{SC}}$.
SC is the algorithm that uses the $S$ matrix to weight errors and loss $\text{loss}_{\text{SC}}$.
TC is the algorithm that uses the $T$ matrix to weight errors and loss $\text{loss}_{\text{SC}}$.
TS is the algorithm that uses the $T$ matrix to weight errors and loss $\text{loss}_{\text{S}}$.
TNS is the algorithm that uses the $T_{n}$ matrix to weight errors and loss $\text{loss}_{\text{S}}$.

\subsection{Small UCI data-sets and Shallow Neural Networks}
The tables below show the mean accuracy on 3 different runs with 3 different random seeds of Nested Cross Validation.
The number of epochs is common for all the algorithms and it is fixed to 400. The learning rate is fixed to 0.0005 and the weight decay rate is fixed to 0.0001.
The optimiser chosen is AdamW.

We reported also the recorded running time of each algorithm.

In order to measure how these new losses behave w.r.t. the baseline (Neural Networks with BCE loss),
we report also the results obtained with the standard Binary Cross Entropy with Logits loss.
We underscore that the times reported have been measured with the \textit{time} GNU/Linux command, recording the 'elapsed' field.

A PC equipped with 32 GB of RAM, 11th Gen Intel(R) Core(TM) i7-11700 @ 2.50GHz with $16$ cores (hyper-trading on) and a
GPU NVIDIA GeForce GTX 1050 Ti with 4GB of memory have been used.

\begin{table}
  \begin{center}
    \rowcolors{2}{gray!25}{white}
    \begin{tabular}{ |c|c|c| }
      \rowcolor{gray!50}
      \hline
      Algorithm     & Mean accuracy         & Time       \\ 
      \hline
      BCE Baseline  & 0.839954              &            \\
      \hline
      SN            & 0.851258              & 8:32s.40   \\
      SC            & 0.849632              & 8:40s.96   \\
      TC            & \textbf{0.852846}     & 8:43s.80   \\
      TS            & 0.851181              & 7:26s.64   \\
      TNS           & 0.848006              & 7:25s.68   \\
      \hline
    \end{tabular}
    \caption{\label{tab:sonar} Results with Sonar data-set}
  \end{center}
\end{table}

\begin{table}
  \begin{center}
    \rowcolors{2}{gray!25}{white}
    \begin{tabular}{ |c|c|c| }
      \rowcolor{gray!50}
      \hline
      Algorithm     & Mean accuracy         & Time       \\ 
      \hline
      BCE Baseline  & 0.712445              &            \\
      \hline
      SN            & 0.727710              & 7:54s.15   \\
      SC            & \textbf{0.752706}     & 7:54s.13   \\
      TC            & 0.747329              & 7:54s.47   \\
      TS            & 0.746237              & 6:50s.27   \\
      TNS           & 0.733157              & 6:51s.32   \\
      \hline
    \end{tabular}
    \caption{\label{tab:haberman} Results with Haberman data-set}
  \end{center}
\end{table}

\begin{table}
  \begin{center}
    \rowcolors{2}{gray!25}{white}
    \begin{tabular}{ |c|c|c| }
      \rowcolor{gray!50}
      \hline
      Algorithm     & Mean accuracy         & Time \\ 
      \hline
      BCE Baseline  & 0.905889              &    \\
      \hline
      SN            & 0.912542              & 7:41s.44 \\
      SC            & 0.913494              & 7:42s.52 \\
      TC            & 0.908799              & 7:38s.59 \\
      TS            & \textbf{0.920161}     & 6:41s.63 \\
      TNS           & 0.919195              & 6:41s.51 \\
      \hline
    \end{tabular}
    \caption{\label{tab:iono} Results with Iono data-set}
  \end{center}
\end{table}

\begin{table}
  \begin{center}
    \rowcolors{2}{gray!25}{white}
    \begin{tabular}{ |c|c|c| }
      \rowcolor{gray!50}
      \hline
      Algorithm     & Mean accuracy         & Time \\ 
      \hline
      BCE Baseline  & 0.970134              &    \\
      \hline
      SN            & 0.974828              & 8:31s.66 \\
      SC            & 0.971888              & 8:14s.50 \\
      TC            & 0.973648              & 8:27s.47 \\
      TS            & 0.975408              & 7:17s.62 \\
      TNS           & \textbf{0.975998}     & 7:16s.87 \\
      \hline
    \end{tabular}
    \caption{\label{tab:breast} Results with Breast data-set}
  \end{center}
\end{table}

\begin{table}
  \begin{center}
    \rowcolors{2}{gray!25}{white}
    \begin{tabular}{ |c|c|c| }
      \rowcolor{gray!50}
      \hline
      Algorithm     & Mean accuracy         & Time     \\ 
      \hline
      BCE Baseline  & 0.968380              &          \\
      \hline
      SN            & 0.972489              & 9:01s.90 \\
      SC            & 0.974248              & 8:58s.29 \\
      TC            & 0.972489              & 9:032:17 \\
      TS            & \textbf{0.977183}     & 7:51s.17 \\
      TNS           & 0.970740              & 7:50s.62 \\
      \hline
    \end{tabular}
    \caption{\label{tab:wdbc} Results with WDBC data-set}
  \end{center}
\end{table}

\begin{table}
  \begin{center}
    \rowcolors{2}{gray!25}{white}
    \begin{tabular}{ |c|c|c| }
      \rowcolor{gray!50}
      \hline
      Algorithm     & Mean accuracy         & Time \\ 
      \hline
      BCE Baseline  & 0.703667              &    \\
      \hline
      SN            & 0.699333              & 8:55s.91 \\
      SC            & 0.702333              & 9:01s.21 \\
      TC            & 0.704333              & 9:05s.64 \\
      TS            & 0.706667              & 7:54s.30 \\
      TNS           & \textbf{0.712000}     & 7:53s.72 \\
      \hline
    \end{tabular}
    \caption{\label{tab:german} Results with German data-set}
  \end{center}
\end{table}

\begin{table}
  \begin{center}
    \rowcolors{2}{gray!25}{white}
    \begin{tabular}{ |c|c|c| }
      \rowcolor{gray!50}
      \hline
      Algorithm     & Mean accuracy         & Time       \\ 
      \hline
      BCE Baseline  & \textbf{0.928959}     &            \\
      \hline
      SN            & 0.928521              & 20:02s.43  \\
      SC            & 0.928871              & 16:41s.31 \\
      TC            & 0.928171              & 20:00s.98  \\
      TS            & 0.928521              & 14:20s.91  \\
      TNS           & \textbf{0.928959}     & 14:25s.79  \\
      \hline
    \end{tabular}
    \caption{\label{tab:rice} Results with Rice data-set}
  \end{center}
\end{table}

\begin{table}
  \begin{center}
    \rowcolors{2}{gray!25}{white}
    \begin{tabular}{ |c|c|c| }
      \rowcolor{gray!50}
      \hline
      Algorithm     & Mean accuracy         & Time \\ 
      \hline
      BCE Baseline  & 0.938420              &    \\
      \hline
      SN            & 0.947838              & 29:43s.35 \\
      SC            & \textbf{0.948128}     & 29:43s.23 \\
      TC            & 0.947838              & 29:43s.17 \\
      TS            & 0.944723              & 29:13s.81 \\
      TNS           & 0.942839              & 29:15s.14 \\
      \hline
    \end{tabular}
    \caption{\label{tab:spambase} Results with Spambase data-set}
  \end{center}
\end{table}

\begin{table}
  \begin{center}
    \rowcolors{2}{gray!25}{white}
    \begin{tabular}{ |c|c|c| }
      \rowcolor{gray!50}
      \hline
      Algorithm     & Mean accuracy         & Time \\ 
      \hline
      BCE Baseline  & 0.9922                &    \\
      \hline
      SN            & \textbf{0.9931}       & 8:37s.90 \\
      \hline
    \end{tabular}
    \caption{\label{tab:mnist} Results with MNIST data-set}
  \end{center}
\end{table}

\section{Conclusions}
We introduce two loss functions for Machine Learning problems and different schemes to build the correlation matrices employed by these losses.

Results with these losses on Neural Networks confirm the theory: the generalised losses present performances that were rarely worse and in general better than the standard case, although we tested it mostly on small problems. In fact, the expected behaviour is observed.

Also, regression tasks could be considered with this losses.

A strategy to build more efficiently and more effective $S$ matrices for Deep Neural Networks should be investigated, in conjunction with bigger data-sets.

Next, the Muon optimizer should be used in order to exploit second order derivatives of the loss function and obtain faster a possible minimum.

Furthermore, Anisotropic Kernels developed in \cite{aioldoni} could be evaluated in order to refine the quality of the similarity matrices $F$. 

At last, in a graphs binary classification setting, given distinct graph kernels and using these losses we will, hopefully, improve the generalisation performances.

\section{Acknowledgements}
We thank Professor Alessandro Sperduti for helpful suggestions on the theoretical part this work.
We thank Professor Gavin C. Cawley for helpful suggestions on the theoretical and experimental part of this work.
We thank Professor Richard W. Hass for helpful comments on an earlier version of this manuscript.
We thank Dr. Stephan Kolassa for insightful suggestions on the losses definition.

\medskip

\printbibliography
\end{document}